\documentclass[10pt,twocolumn,letterpaper]{article}
\usepackage[letterpaper,hmargin=0.71in,top=0.73in,bottom=0.77in,footskip=25pt]{geometry}
\usepackage[T1]{fontenc}
\usepackage{amsmath,newtxtext,newtxmath}
\usepackage{microtype,graphicx,xcolor}
\usepackage{booktabs,multirow,makecell,enumitem}
\usepackage{caption,titlesec,balance}
\usepackage[numbers,sort&compress]{natbib}
\usepackage{xurl}
\usepackage{hyperref}
\newcommand{\doi}[1]{\href{https://doi.org/#1}{doi:#1}}

\definecolor{linkblue}{HTML}{204D73}
\hypersetup{
  pdftitle={DyGS-Dataset: A High-Fidelity and Temporal-stable Dynamic 3DGS Dataset},
  pdfauthor={Xiang Li, Wenhui Song, Chao Wang, Jiayu Yang, Jiahao Wu, Jie Liang, Kaiqiang Xiong, Ronggang Wang},
  pdfkeywords={dynamic 3D Gaussian splatting, 3D Gaussian splatting, dataset, compression, free-viewpoint rendering},
  colorlinks=true, linkcolor=linkblue, citecolor=linkblue, urlcolor=linkblue
}
\newcommand{\natexlab}[1]{}
\setlist[itemize]{leftmargin=1.4em,topsep=3pt,itemsep=2pt,parsep=0pt}
\titleformat{\section}{\large\bfseries}{\thesection}{0.6em}{}
\titleformat{\subsection}{\normalsize\bfseries}{\thesubsection}{0.6em}{}
\titlespacing*{\section}{0pt}{10pt plus 2pt minus 1pt}{5pt}
\titlespacing*{\subsection}{0pt}{8pt plus 1pt minus 1pt}{4pt}
\title{\bfseries DyGS-Dataset: A High-Fidelity and\\
  Temporal-stable Dynamic 3DGS Dataset}
\newcommand{\publicationnote}{Author version. Published in \emph{ACM Multimedia 2026}, pp.~5349--5358.
  \href{https://doi.org/10.1145/3767308.3835091}{doi:10.1145/3767308.3835091}.
  \textcopyright~2026 The Authors. \href{https://creativecommons.org/licenses/by-nc-nd/4.0/}{CC BY-NC-ND 4.0}.}
\newcommand{\researcher}[3]{%
  \href{https://orcid.org/#2}{\textcolor{black}{#1}}\textsuperscript{#3}}
\author{%
  \researcher{Xiang Li}{0009-0000-9159-8527}{1,2,3}\qquad
  \researcher{Wenhui Song}{0009-0005-6410-5447}{1,2,3}\qquad
  \researcher{Chao Wang}{0000-0002-9698-6737}{2}\thanks{Corresponding authors.\newline\publicationnote}\qquad
  \researcher{Jiayu Yang}{0000-0001-9729-1294}{2}\\[3pt]
  \researcher{Jiahao Wu}{0009-0003-2859-5165}{2,3}\qquad
  \researcher{Jie Liang}{0009-0006-0212-106X}{2,3}\qquad
  \researcher{Kaiqiang Xiong}{0000-0002-9744-1173}{2,3}\qquad
  \researcher{Ronggang Wang}{0000-0003-0873-0465}{1,2,3}\footnotemark[1]\\[7pt]
  \small\textsuperscript{1}\,School of Software and Microelectronics, Peking University, Beijing, China\\
  \small\textsuperscript{2}\,Pengcheng Laboratory, Shenzhen, China\\
  \small\textsuperscript{3}\,Guangdong Provincial Key Laboratory of Ultra High Definition Immersive Media Technology,\\
  \small Shenzhen Graduate School, Peking University, Shenzhen, China}

\date{}
\newcommand{\paperabstract}{%
  \begin{minipage}{0.91\textwidth}
    \small
    \setlength{\parindent}{1em}
    \setlength{\parskip}{2pt}
    \centerline{\large\bfseries Abstract}
    \noindent
Dynamic 3D Gaussian Splatting (3DGS) is becoming an important representation for dynamic scene rendering and reusable 3D content. Yet most existing dynamic-scene resources are released as videos or synchronized multi-view observations rather than as native Gaussian assets. This limits their utility for asset-level studies, where researchers operate directly on reconstructed dynamic Gaussian primitives and would otherwise need to introduce an additional reconstruction and export stage before any asset-level study can begin.

We present \textbf{DyGS-Dataset}, a native dynamic 3DGS dataset in which each sequence is represented as a temporally organized collection of explicit per-frame Gaussian assets. DyGS-Dataset is built through a two-stage pipeline: we first reconstruct a temporally coherent anchor-based teacher sequence and then convert each frame into standard native 3DGS primitives. This design preserves strong visual quality while improving the temporal stability of the released assets.

In addition to the Gaussian assets, DyGS-Dataset includes aligned camera metadata, semantic augmentation, and proxy geometry, together with quantitative and qualitative validations on rendering fidelity, temporal behavior, and representative asset-level studies. These results indicate that DyGS-Dataset is a useful native dynamic Gaussian resource for asset-level studies of rendering, semantic access, interaction, and compression.
\par

\medskip
\noindent\textbf{Keywords}\enspace dynamic 3D Gaussian splatting, 3D Gaussian splatting, dataset, compression, free-viewpoint rendering
  \end{minipage}\par}

\makeatletter
\renewcommand{\@maketitle}{%
  \begingroup
  \centering
  {\LARGE\@title\par}
  \vspace{10pt}
  {\large\begin{tabular}[t]{c}\@author\end{tabular}\par}
  \vspace{10pt}\paperabstract
  \vspace{10pt}
  \endgroup}
\makeatother

\begin{document}
\maketitle

\section{Introduction}

3D Gaussian Splatting (3DGS) has emerged as an efficient representation for high-fidelity real-time rendering and volumetric video \cite{Kerbl2023GaussianSplatting}. Extending 3DGS to dynamic scenes has further broadened its role: dynamic 3DGS is increasingly used not only for reconstruction, but also as a reusable scene representation for rendering, editing, analysis, and interaction \cite{pumarola2021d, park2021nerfies, park2021hypernerf, Yang2024Deformable3DGS, Wu2024FourDGS, luiten2024dynamic}. This trend reflects the growing importance of reusable 3D content and free-viewpoint visual media across a range of graphics and vision applications \cite{rauschnabel2022xr, burdea2003virtual, speicher2019mixed}.

This shift exposes a release-level data gap. Existing dynamic scene datasets and capture corpora have substantially advanced dynamic scene reconstruction \cite{li2022n3dv, xu20234k4d, jin2023capture}, but they are typically released as multiview videos rather than as temporally organized native 3DGS assets. What is still missing is a standardized dataset whose primary release object is the reusable dynamic Gaussian asset itself, enabling direct asset-level studies such as rendering, analysis, export, and compression.

In principle, such assets could be reconstructed from public captures on demand. However, doing so introduces an additional method-dependent stage involving reconstruction, export, and post-processing, which increases experimental cost and complicates controlled comparison across asset-level studies. Public method artifacts are also not a sufficient substitute: they are often heterogeneous in representation, incomplete in metadata, and not curated for standardized reuse. This issue is becoming increasingly significant in practice. Modern 3D pipelines and exchange formats are beginning to support native Gaussian representations, as reflected by the Khronos KHR\_gaussian\_splatting extension for glTF \cite{khronos2025khrgaussiansplatting}. Meanwhile, dynamic 3DGS compression and transmission are attracting growing attention in both academia and industry \cite{MPEG_N472_2025, MPEG_N473_2025}, especially in scenarios where only reconstructed Gaussian sequences are available without access to the original images. In addition, existing dynamic Gaussian methods adopt diverse internal parameterizations, including anchor-based, deformation-based, persistent, and native 4D formulations \cite{Lu2024ScaffoldGS, Yang2024Deformable3DGS, luiten2024dynamic, Wu2024FourDGS, Yang2024Native4DGS}, which further motivates a compatibility-oriented dataset released directly in a standard native 3DGS format.

\begin{figure}[t]
  \centering
  \includegraphics[alt={Single-column overview figure for DyGS-Dataset showing native dynamic Gaussian assets together with semantic augmentation, geometry utility, and compression.},width=\linewidth,trim=4cm 14.5cm 4cm 8cm,clip]{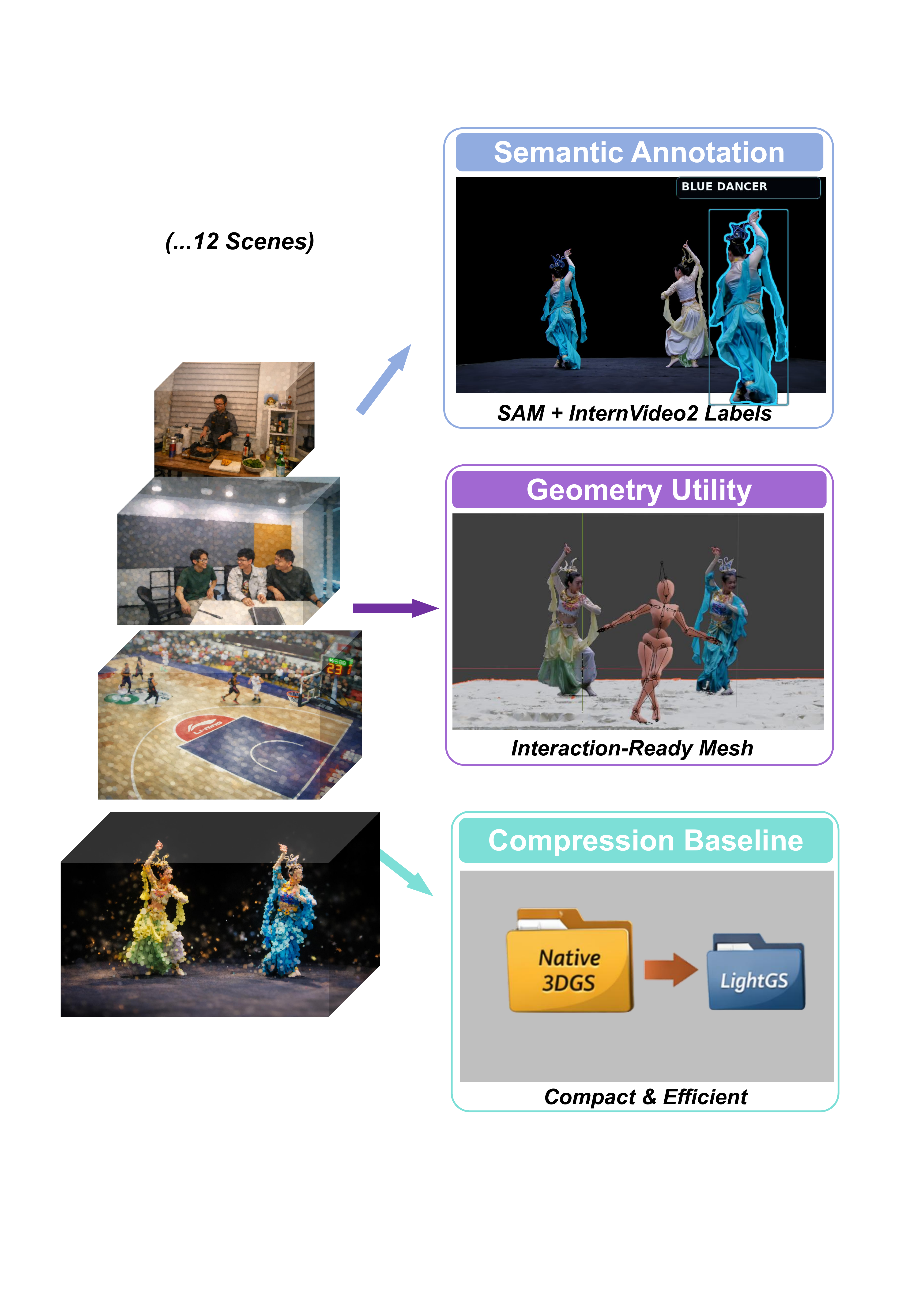}
  \caption{Representative task diversity in DyGS-Dataset. The figure highlights native dynamic Gaussian assets together with semantic augmentation, geometry utility, and compression, showing that the dataset supports multiple asset-level research uses rather than only static rendering.}
  \label{fig:task_diversity_overview}
\end{figure}

In this paper, we present \textbf{DyGS-Dataset}\footnote{The dataset is publicly available at \url{https://huggingface.co/datasets/LeeXiangNO1/DyNativeGaussian_sequence}.}, a native dynamic 3DGS dataset released directly as temporally organized Gaussian assets. We construct the dataset through a dedicated two-stage pipeline that first reconstructs a temporally coherent anchor-based teacher sequence and then converts it into standard native 3DGS primitives. We contribute a dataset centered on explicit dynamic Gaussian assets as the primary object of study. Figure~\ref{fig:task_diversity_overview} provides a compact single-column overview of the task diversity supported by DyGS-Dataset, illustrating that the released native Gaussian assets are intended for more than a single isolated use case.

The key idea behind DyGS-Dataset is that the final release format matters. A dataset intended for asset-level research should preserve native Gaussian structure, support direct rendering and inspection, and remain compatible with asset-level use. It should also provide more than visually plausible outputs. A useful native dynamic Gaussian dataset should exhibit stable temporal behavior, expose sufficient structure for semantic augmentation, provide usable geometry or proxy geometry for interaction-oriented studies, and support straightforward reuse in asset-level studies such as compression. Figure~\ref{fig:task_diversity_overview} provides a compact overview of these representative use cases, illustrating that the released native Gaussian assets are intended for more than a single isolated rendering scenario.

To substantiate the practical value of DyGS-Dataset, we evaluate it from multiple complementary perspectives. We enable semantic access to dynamic Gaussian assets through 2D-to-3D association and semantic augmentation based on SAM/SAM2-style segmentation \cite{kirillov2023segmentanything, ravi2024sam2} and InternVideo2-based semantic labeling \cite{wang2024internvideo2}. We then analyze temporal consistency of rendered sequences following a TecoGAN-style protocol \cite{chu2020tecogan}, treating temporal stability as a dataset reliability criterion. In addition, we examine geometry utility through proxy geometry suitable for interaction-oriented studies. Finally, we include a LightGaussian-based compression baseline (LightGS in Figure~\ref{fig:task_diversity_overview}) \cite{lightgaussian} to demonstrate that the dataset can support asset-level studies such as native Gaussian compression. Together, these analyses show that the released assets are usable for asset-level research.

Our main contributions are summarized as follows:
\begin{itemize}
    \item We present \textbf{DyGS-Dataset}, a native dynamic 3DGS dataset released as temporally organized explicit Gaussian assets rather than only RGB videos or multi-view observations.
    \item We describe a standardized and reproducible dataset construction and organization pipeline whose teacher-to-native conversion is, to our knowledge, the first effective extraction method for anchor-based dynamic representations, producing GraphDECO-compatible native assets with negligible export degradation together with aligned metadata and temporal diagnostics.
    \item We build a semantic augmentation layer for dynamic Gaussian assets and validate the dataset through semantic access, temporal-consistency analysis, geometry utility, and a compression-oriented baseline.
    \item We position DyGS-Dataset as a reusable resource for native dynamic Gaussian research and as a practical basis for future asset-level studies including rendering, semantic access, interaction, compression, and streaming.
\end{itemize}

\section{Related Work}
\subsection{Dynamic Scene Datasets}
Dynamic scene datasets have played a foundational role in free-viewpoint rendering, volumetric video, and dynamic scene reconstruction. Most existing resources are released as monocular videos, synchronized multi-view captures, or related sensor streams \cite{li2022n3dv, pumarola2021d, park2021nerfies, park2021hypernerf, xu20234k4d, jin2023capture}. Such datasets are naturally well suited to training and evaluating reconstruction systems, since their primary goal is to recover dynamic 3D structure and appearance from observations. However, they do not directly expose the reconstructed representation itself as a reusable dynamic asset. Our work addresses a different need: a dataset whose first-class release object is the native dynamic Gaussian asset.

\subsection{Gaussian and 3DGS Datasets}
3D Gaussian Splatting (3DGS) represents scenes as anisotropic 3D Gaussians and enables high-fidelity real-time rendering through differentiable splatting \cite{Kerbl2023GaussianSplatting}. Subsequent work has improved stability, scalability, and practical utility, for example through antialiasing-aware rendering \cite{Yu2024MipSplatting}, mesh extraction \cite{Guedon2024SuGaR}, anchor-based organization \cite{Lu2024ScaffoldGS}, and compact feature parameterizations built on efficient encodings such as Instant-NGP, K-Planes, HexPlane, and Tensor4D \cite{Muller2022InstantNGP, FridovichKeil2023KPlanes, cao2023hexplane, Shao2023Tensor4D}. Despite this progress, Gaussian assets are still often released as method artifacts rather than as curated datasets structured for reuse. DyGS-Dataset differs in that it is centered on dynamic Gaussian assets as a dataset modality, with consistent sequence organization and metadata designed for downstream applications.

\subsection{Dynamic Gaussian Representations}
Extending Gaussian splatting to dynamic content introduces challenges such as non-rigid motion, temporal correspondence, occlusion, and view-dependent appearance over time. Existing dynamic Gaussian methods explore several modeling paradigms. Canonical-space formulations with learned deformation fields explicitly map shared primitives to time-varying states \cite{Yang2024Deformable3DGS}. Persistent or explicitly tracked Gaussians have also been explored for dynamic view synthesis and tracking \cite{luiten2024dynamic, lee2024ex4dgs}. Holistic space-time formulations, including 4D Gaussian variants, incorporate temporal structure more directly into the representation \cite{Wu2024FourDGS, Yang2024Native4DGS, gao2024gaussianflow, jiang2024hifi4g}. In all of these approaches, the primary contribution is methodological: improving reconstruction quality, rendering efficiency, or representational expressiveness. Our goal is different. We build on dynamic Gaussian modeling in order to curate a reusable dataset of native dynamic Gaussian assets.

\begin{figure*}[!t]
  \centering
  \begingroup
  \setlength{\unitlength}{\dimexpr\linewidth/1000\relax}%
  \setlength{\fboxsep}{0pt}%
  \makebox[0pt][l]{\includegraphics[alt={The pipeline transfers anchors between frames, expands them into Gaussians, and fits spherical harmonics to the view-dependent colors.},width=\linewidth,trim=10cm 10cm 12cm 7cm,clip]{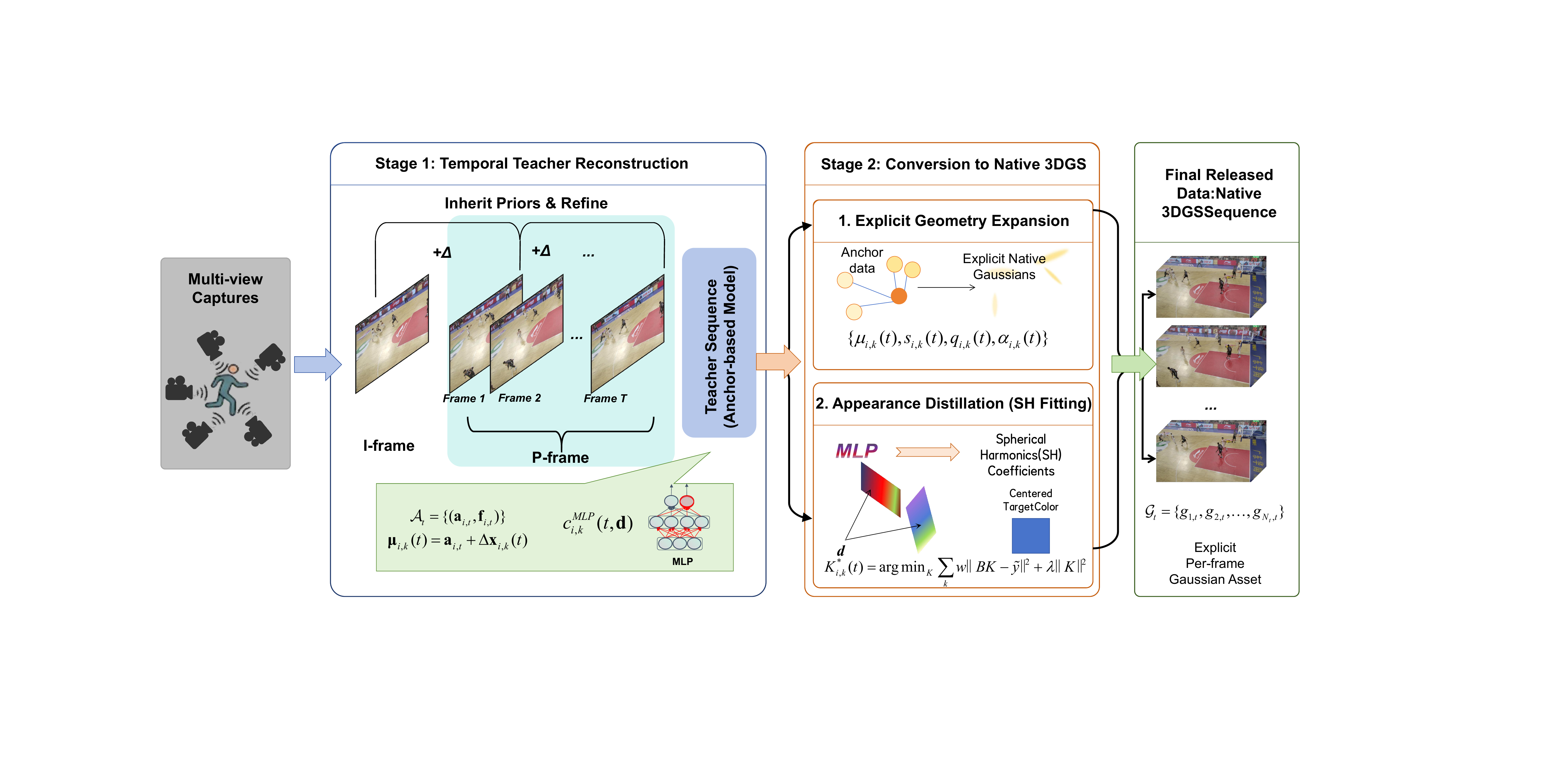}}%
  \begin{picture}(1000,423.1)
    \put(641.0,32.8){\colorbox{white}{\makebox(8.2,6.95){\resizebox{!}{1.9bp}{$v$}}}}
  \end{picture}%
  \endgroup\par\vspace{10.7pt}
  \caption{Overview of the DyGS-Dataset construction pipeline. We first reconstruct a temporally coherent anchor-based teacher sequence from calibrated multi-view captures using an I/P-frame strategy. We then convert each teacher frame into a native dynamic 3DGS asset by explicitly expanding the teacher Gaussians and distilling the view-dependent color branch into low-order spherical harmonics, producing a time-ordered sequence of GraphDECO-compatible per-frame Gaussian assets.}
  \label{fig:dataset_pipeline}
\end{figure*}

\begin{figure*}[t]
  \centering
  \makebox[\linewidth][c]{\sffamily\large Dataset Overview and Diversity of DyGS-Dataset}\par
  \includegraphics[alt={The scene summary covers twelve sequences across four collections. Plots compare motion, Gaussian counts, scale, and anisotropy.},width=0.985\textwidth,trim=0 0 0 38bp,clip]{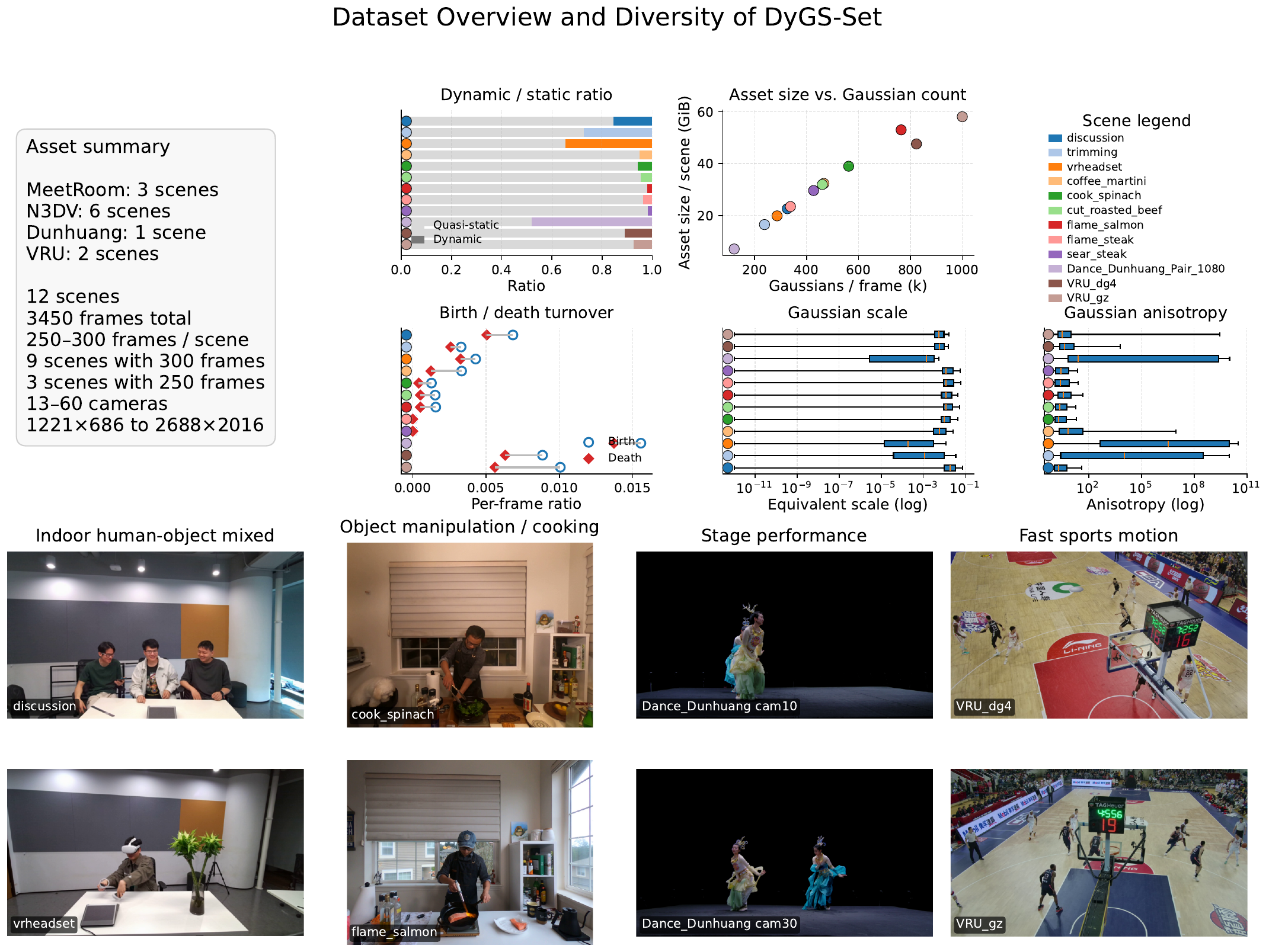}
  \caption{Qualitative overview of dataset diversity in DyGS-Dataset. From left to right: MeetRoom captures indoor daily activities; N3DV focuses on multi-view cooking dynamics; Dunhuang combines large-amplitude limb motion with non-rigid performance motion; and VRU features fast sports motion. Together, these groups illustrate that DyGS-Dataset spans markedly different content types, motion scales, and capture conditions.}
  \label{fig:dataset_diversity_overview}
\end{figure*}

\section{DyGS-Dataset}
\label{sec:method}

This section describes the construction and characterization of \textbf{DyGS-Dataset}. We first introduce the release format and overall pipeline in Sec.~\ref{sec:method:format}, then describe temporal teacher reconstruction in Sec.~\ref{sec:method:teacher}, and native 3DGS conversion in Sec.~\ref{sec:method:conversion}.

\subsection{Release Format and Pipeline Overview}
\label{sec:method:format}

DyGS-Dataset is built in two stages: a temporally coherent teacher reconstruction followed by conversion to GraphDECO-style native 3DGS PLY assets \cite{Kerbl2023GaussianSplatting}. Here, distillation serves as a \emph{representation conversion} step.

For a scene with $T+1$ timestamps, the released sequence is
\begin{equation}
\label{eq:dataset_sequence}
\{\mathcal{G}_0,\mathcal{G}_1,\ldots,\mathcal{G}_T\},
\end{equation}
where each $\mathcal{G}_t$ is a native 3DGS asset for frame $t$. Temporal coherence comes from the teacher stage, while the released assets remain explicit per-frame Gaussians compatible with standard 3DGS toolchains.

\subsection{Temporal Teacher Reconstruction}
\label{sec:method:teacher}

We first reconstruct a temporally coherent anchor-based teacher sequence from calibrated multi-view captures. The teacher follows a streamable dynamic reconstruction design \cite{tang2025compressing} and adopts a Scaffold-style anchor representation \cite{Lu2024ScaffoldGS}. The input at each timestamp is a set of calibrated multi-view images for that frame.

We choose this anchor-based teacher for a practical temporal-stability reason. In our experiments, once the first frame has learned a reliable anchor layout together with the lightweight decoder MLPs that map anchor features to Gaussian attributes---including opacity, color, scale, and rotation/quaternion in a Scaffold-style formulation---these decoder branches can be inherited by subsequent frames and kept fixed while the reconstruction updates only the time-varying anchor states and newly introduced regions. This substantially reduces frame-to-frame appearance drift and makes the reconstructed sequence noticeably less jittery over time.

Reconstruction therefore follows an I/P-frame strategy. The first frame is optimized as an I-frame from scratch, while each subsequent frame is reconstructed as a P-frame by inheriting the previous anchors and decoder MLPs and refining only the newly introduced temporal changes. In challenging cases, an additional residual refinement stage is enabled after the main P-frame optimization. This design yields teacher sequences with stronger temporal stability than independently reconstructing each frame.

The resulting teacher is not a native 3DGS sequence. Instead, each frame is represented by an anchor-based neural model with anchor set $\mathcal{A}_t=\{(\mathbf{a}_{i,t},\mathbf{f}_{i,t})\}_{i=1}^{M_t}$, where $\mathbf{a}_{i,t}$ denotes the anchor position and $\mathbf{f}_{i,t}$ denotes its latent feature. Each anchor predicts multiple offset Gaussians together with their rendering attributes. In practice, Gaussian centers are obtained by adding learned offsets to anchor positions, while scale, rotation, opacity, and color are decoded from the anchor features through lightweight branches. Appearance remains view dependent through a color MLP conditioned on anchor features and viewing direction. Thus, the teacher provides strong temporal reconstruction quality, but its representation is still tied to an anchor-based neural model rather than a directly reusable native 3DGS format.

\begin{figure*}[t]
  \centering
  \includegraphics[alt={Four images taken from different cameras at different times show the ball and its holder, with inset details.},width=0.96\textwidth]{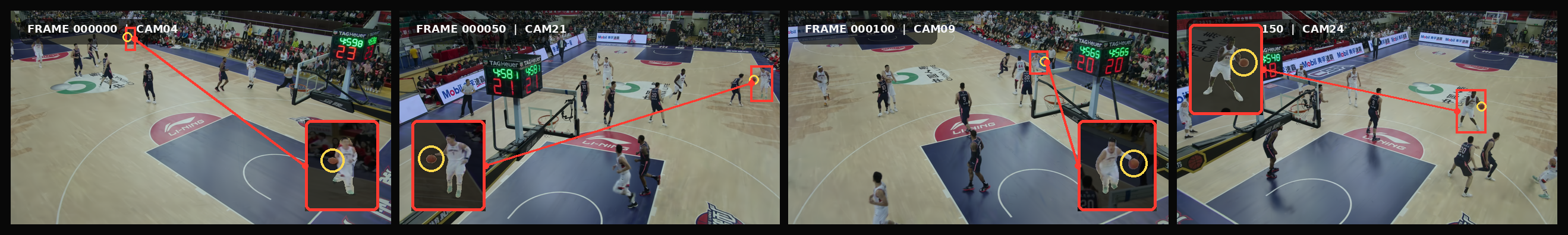}
  \caption{Example of semantic augmentation on a dynamic sports scene. The query targets the current ball holder and retrieves the corresponding athlete across multiple timestamps and viewpoints. The highlighted regions show that the semantic augmentation layer can support temporally varying, entity-level access to native dynamic Gaussian assets rather than only static per-frame labels.}
  \label{fig:holder_query_example}
\end{figure*}

\begin{table*}[!t]
  \caption{Rendering fidelity on representative DyGS-Dataset subsets. The last row reports teacher values with native-asset values in parentheses. The 3DGS and 4DGS results on VRU\_gz are from LocalDyGS~\cite{wu2025localdygs}, Table~3. Static 3DGS was evaluated on frame~0.}
  \label{tab:baseline_performance}
  \centering
  \setlength{\tabcolsep}{3.2pt}
  \resizebox{\textwidth}{!}{%
  \begin{tabular}{l|ccc|ccc|ccc|ccc|ccc}
    \toprule
    \multirow{2}{*}{Method} &
    \multicolumn{3}{c|}{VRU\_gz} &
    \multicolumn{3}{c|}{N3DV} &
    \multicolumn{3}{c|}{MeetRoom} &
    \multicolumn{3}{c|}{VRU\_dg4} &
    \multicolumn{3}{c}{Dance-Dunhuang} \\
    \cmidrule(lr){2-4} \cmidrule(lr){5-7} \cmidrule(lr){8-10} \cmidrule(lr){11-13} \cmidrule(lr){14-16}
    & PSNR$\uparrow$ & SSIM$\uparrow$ & LPIPS$\downarrow$
    & PSNR$\uparrow$ & SSIM$\uparrow$ & LPIPS$\downarrow$
    & PSNR$\uparrow$ & SSIM$\uparrow$ & LPIPS$\downarrow$
    & PSNR$\uparrow$ & SSIM$\uparrow$ & LPIPS$\downarrow$
    & PSNR$\uparrow$ & SSIM$\uparrow$ & LPIPS$\downarrow$ \\
    \midrule
    3DGS (Static) & 30.50 & 0.949 & 0.171 & 29.12 & 0.932 & 0.198 & 30.86 & 0.946 & 0.158 & 26.34 & 0.889 & 0.223 & 37.21 & 0.982 & 0.048 \\
    4DGS & 28.32 & 0.930 & 0.186 & 31.45 & 0.945 & 0.145 & 31.62 & 0.952 & 0.121 & 27.08 & 0.903 & 0.176 & 33.13 & 0.972 & 0.067 \\
    Deformable-3DGS & 29.87 & 0.941 & 0.159 & 32.13 & 0.948 & 0.132 & 32.24 & 0.956 & 0.109 & 27.74 & 0.910 & 0.160 & 35.89 & 0.975 & 0.058 \\
    Tensor4D & --- & --- & --- & 30.89 & 0.941 & 0.158 & 30.98 & 0.948 & 0.134 & 26.61 & 0.898 & 0.188 & 35.23 & 0.971 & 0.064 \\
    HexPlane & 29.94 & 0.937 & 0.091 & 31.70 & 0.942 & 0.075 & 32.41 & 0.955 & 0.060 & 28.05 & 0.922 & 0.113 & 36.12 & 0.978 & 0.058 \\
    \makecell[l]{DyGS-Dataset\\ teacher\\ (native asset)} &
    \makecell[c]{30.86\\(30.43)} & \makecell[c]{0.941\\(0.937)} & \makecell[c]{0.053\\(0.055)} &
    \makecell[c]{32.23\\(32.33)} & \makecell[c]{0.959\\(0.959)} & \makecell[c]{0.047\\(0.047)} &
    \makecell[c]{32.85\\(32.90)} & \makecell[c]{0.962\\(0.962)} & \makecell[c]{0.033\\(0.033)} &
    \makecell[c]{28.70\\(28.39)} & \makecell[c]{0.918\\(0.915)} & \makecell[c]{0.072\\(0.074)} &
    \makecell[c]{37.28\\(37.21)} & \makecell[c]{0.976\\(0.975)} & \makecell[c]{0.035\\(0.035)} \\
    \bottomrule
  \end{tabular}%
  }
\end{table*}
Concretely, for the $k$-th offset Gaussian expanded from anchor $i$ at time $t$, the teacher geometry is generated as
\begin{equation}
\mathbf{x}_{i,k,t}=\mathbf{a}_{i,t}+\Delta\mathbf{x}_{i,k,t},
\end{equation}
where $\Delta\mathbf{x}_{i,k,t}$ is the learned anchor-relative offset. The teacher appearance remains implicit and view dependent:
\begin{equation}
\alpha_{i,k,t}=f_{\text{opacity}}(\mathbf{f}_{i,t}),\qquad
\mathbf{c}_{i,k,t}(\mathbf{d})=f_{\text{color}}([\mathbf{f}_{i,t},\mathbf{d}]),
\end{equation}
where $\alpha_{i,k,t}$ denotes opacity, $\mathbf{c}_{i,k,t}(\mathbf{d})$ denotes the RGB color under viewing direction $\mathbf{d}$, and $[\cdot,\cdot]$ denotes feature concatenation. These two expressions explain why the teacher provides a stronger reconstruction prior than a plain per-frame native export: geometry is anchor organized, while color is still represented by a learned directional function.

\subsection{Native 3DGS Conversion}
\label{sec:method:conversion}

The second stage converts each teacher frame into a standard explicit 3DGS representation while keeping the teacher geometry unchanged. We first explicitly instantiate the Gaussian primitives predicted by the teacher. For frame $t$, each retained Gaussian keeps the teacher geometry and opacity, while its center, scale, and rotation are rewritten into the standard native Gaussian parameterization used by GraphDECO-style assets. After this explicit expansion, the remaining mismatch is primarily in appearance, since the teacher still predicts view-dependent color through an MLP.

We therefore distill the teacher appearance into low-order spherical harmonics (SH) using the observed camera directions as fitting views. For each retained Gaussian, the SH coefficients are obtained by solving a weighted ridge regression:
\begin{equation}
\begin{aligned}
&\mathbf{K}_{i,k}^{\star}(t)=
\arg\min_{\mathbf{K}} \\
&\quad \sum_{v\in\mathcal{V}_{\text{fit}}}
w_{i,k,v}(t)
\left\|
\mathbf{B}_{i,k,v}(t)\mathbf{K}
-
\tilde{\mathbf{y}}_{i,k,v}(t)
\right\|_2^2
\;+\;
\lambda\|\mathbf{K}\|_F^2,
\end{aligned}
\end{equation}
where $\mathbf{B}_{i,k,v}(t)$ stacks SH basis values up to degree~$3$ ($16$ coefficients per color channel) for view $v$, $\tilde{\mathbf{y}}_{i,k,v}(t)$ denotes the teacher RGB target, and $\lambda$ is the ridge regularizer. The fitting weight combines opacity and coarse visibility:
\begin{equation}
w_{i,k,v}(t)=
\alpha_{i,k}(t)\left((1-\beta)+\beta\,T^{\text{before}}_{i,k,v}(t)\right),
\end{equation}
where $\alpha_{i,k}(t)$ is the teacher opacity, $T^{\text{before}}_{i,k,v}(t)$ is an approximate front-to-back transmittance term, and $\beta$ controls the strength of occlusion modulation. This makes the final release compatible with standard native 3DGS loaders while preserving the teacher geometry and most of its appearance behavior.

After SH fitting, each frame is exported as a GraphDECO-compatible PLY file with standard native 3DGS attributes, including position, zero normals, SH color coefficients, opacity, scale, and rotation. The final DyGS-Dataset release is therefore a time-ordered sequence of explicit per-frame PLY files. This degree-$3$ SH export is faithful in practice: on the static Mip-NeRF360 scenes the exported native asset stays within $0.08$\,dB PSNR of the MLP teacher, with the main residual appearing at unsupervised off-plane views rather than as global specular collapse.

\begin{table*}[t]
  \centering
  \footnotesize
  \setlength{\tabcolsep}{4pt}
  \renewcommand{\arraystretch}{1.08}
  \caption{Dataset portrait of DyGS-Dataset summarized by source collection. ``Sub-scenes'' denotes the number of released sequences in each collection, while Gaussian and asset statistics are reported as group-level summaries. Resolution refers to cam00. Figure~\ref{fig:dataset_diversity_overview} uses each sequence's maximum width and height.}
  \resizebox{\textwidth}{!}{%

  \begin{tabular}{llclccccl}
    \toprule
    Dataset & Sub-scenes & Frames & Dynamic category & Cameras & Resolution & Avg. Gauss / frame & Asset size & Released assets \\
    \midrule
    Dunhuang & 1 & 250 & \makecell[l]{stage / human /\\ non-rigid} & 60 & 1920$\times$1080 & \makecell[c]{121.1k\\(92.1k--143.2k)} & 7.09 GiB & \makecell[l]{cam / native 3DGS /\\ sparse proxy} \\
    VRU & 2 & 250 & \makecell[l]{sports / human /\\ non-rigid} & 34 & 1920$\times$1080 & \makecell[c]{911.9k\\(528.9k--1203.9k)} & 105.60 GiB & \makecell[l]{cam / native 3DGS /\\ partial sparse proxy} \\
    MeetRoom & 3 & 300 & \makecell[l]{indoor / human-centered /\\ mixed} & 13 & \makecell[c]{1211$\times$679--\\1219$\times$684} & \makecell[c]{283.5k\\(233.8k--348.9k)} & 58.93 GiB & \makecell[l]{cam /\\native 3DGS} \\
    N3DV & 6 & 300 & \makecell[l]{indoor / object-centric /\\ mixed} & 18--21 & \makecell[c]{2668$\times$2002--\\2683$\times$2013} & \makecell[c]{503.3k\\(292.5k--794.2k)} & 209.23 GiB & \makecell[l]{cam /\\native 3DGS} \\
    \bottomrule
  \end{tabular}
  }

  \label{tab:dataset_portrait}
\end{table*}

\section{Experiments}
\label{sec:experiments}

In DyGS-Dataset, anchor-based color distillation is a key enabling construction step. The purpose of this section is therefore to validate the released native assets at the dataset level: whether the exported sequences preserve rendering fidelity, retain useful temporal stability, and remain suitable for downstream applications.

\subsection{Experimental Setup}
\label{sec:distill_setup}

We evaluate the released DyGS-Dataset assets after teacher reconstruction and native export. For rendering fidelity, we report PSNR, SSIM, and LPIPS \cite{zhang2018unreasonable} as per-sequence and group-level means. For temporal stability, we follow a TecoGAN-style protocol \cite{chu2020tecogan}. We report dataset-level tOF statistics across all 12 released scenes and additionally report both tOF and tLP100 on a representative sequence. Both VRU sequences use cam00, cam10, cam20, and cam30 for fidelity. Temporal evaluation uses four views for VRU\_dg4 and all 34 views for VRU\_gz.

\subsection{Dataset Quality}
\label{sec:method:dataset_quality}

We first report the overall fidelity of the released DyGS-Dataset assets across the main subsets. For DyGS-Dataset, we report both the before-distillation teacher values and the after-distillation native-asset values in the same row so that the table makes the release conversion explicit. The external baselines use results from earlier LocalDyGS experiments. Their evaluation settings may differ from ours.

Table~\ref{tab:baseline_performance} summarizes PSNR, SSIM, and LPIPS on representative subsets. The main observation is that the exported native assets remain within a competitive fidelity range after conversion.

We next measure the conversion cost from the undistilled teacher representation to the released native assets. This is a more dataset-oriented comparison than a method leaderboard, because it directly answers whether the release process preserves the appearance quality of the source assets.

The aggregate result is that native export introduces only a limited appearance penalty at the group level. PSNR changes remain small, with $+0.1003$ on N3DV, $+0.0499$ on MeetRoom, and $-0.0740$ on Dunhuang, while SSIM and LPIPS shifts remain controlled. From a dataset perspective, this means the release format is not dramatically degrading the teacher representation, which supports the practical usability of the final assets.

\begin{figure*}[!t]
  \centering
  \includegraphics[alt={Two rows compare the reference and rendered frames and show changes and optical flow between frames 95 and 100.},width=0.9\linewidth,trim=20cm 15cm 28cm 15cm,clip]{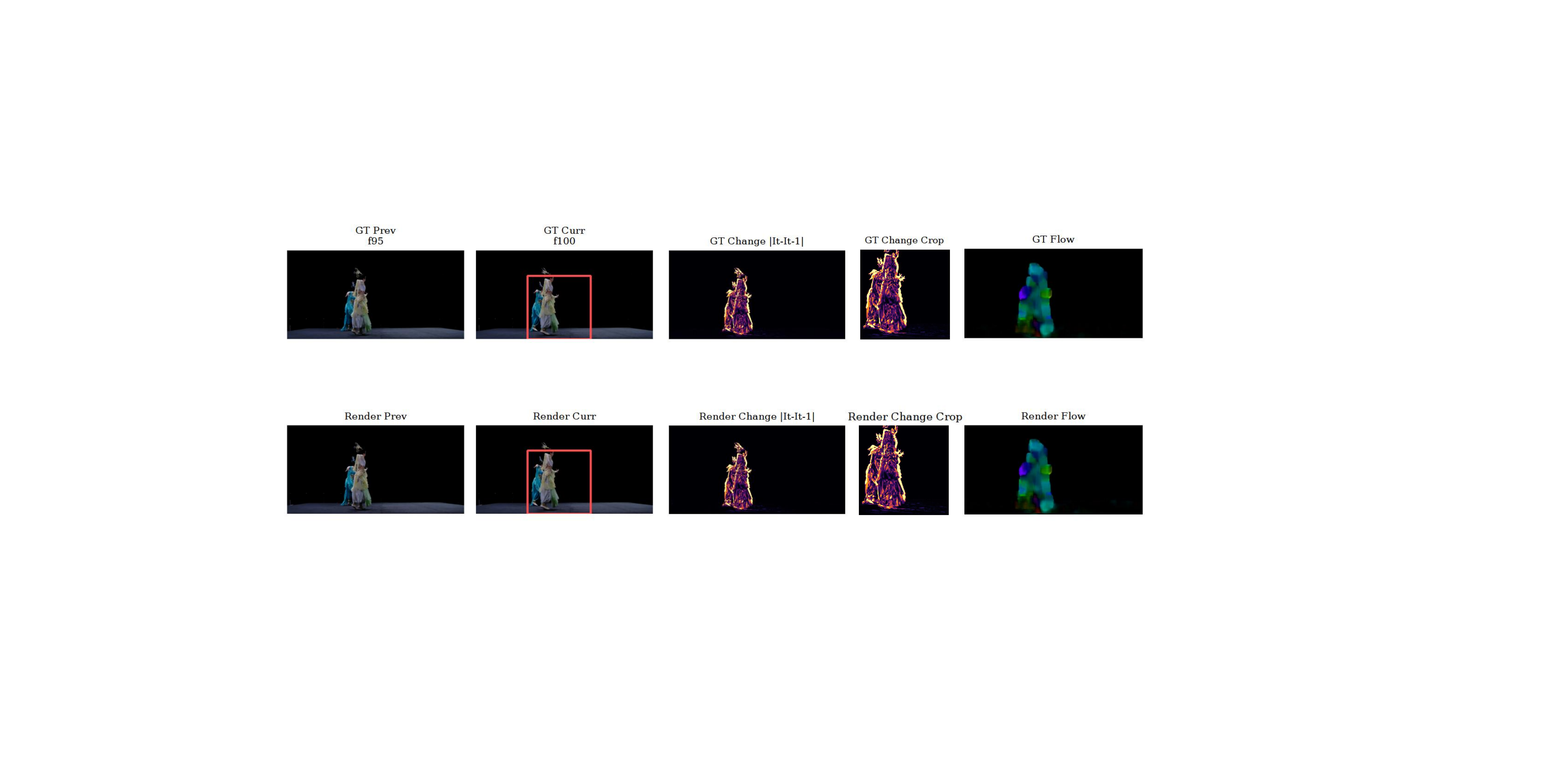}
  \caption{Temporal alignment on Dance\_Dunhuang\_Pair\_1080 for cam10, frames 95 and 100. The top row shows ground truth and the bottom row shows the rendering. Columns show the previous and current frames, the change map, a detail crop, and optical flow.}
  \label{fig:distill_temporal_visualization}
\end{figure*}
DyGS-Dataset currently covers 12 scenes and 3450 frames in total, with 250--300 frames per scene. Table~\ref{tab:dataset_portrait} provides a compact group-level portrait of the dataset organized by source collection. Figure~\ref{fig:dataset_diversity_overview} provides a qualitative overview of the four source collections. Table~\ref{tab:construction_cost} further reports the wall-clock time and GPU resources used to build each collection, measured from our preparation logs; the teacher stage dominates the cost while native export is lightweight.

\begin{table}[t]
  \centering
  \footnotesize
  \setlength{\tabcolsep}{3.8pt}
  \renewcommand{\arraystretch}{1.15}
  \begin{tabular}{llrlrl}
    \toprule
    Dataset & Stage & Time (h) & GPU & \#GPU & Mem. (GB) \\
    \midrule
    N3DV     & Teacher      & 58  & A100 80G & 1 & 28 \\
             & Native asset & 1.8 & A100 80G & 8 & 9/GPU \\
    \midrule
    MeetRoom & Teacher      & 58  & A100 80G & 1 & 21 \\
             & Native asset & 1.3 & A100 80G & 8 & 7/GPU \\
    \midrule
    VRU      & Teacher      & 49  & A100 80G & 1 & 40 \\
             & Native asset & 1.8 & A100 80G & 8 & 12/GPU \\
    \midrule
    Dunhuang & Teacher      & 49  & A100 80G & 1 & 15 \\
             & Native asset & 0.8 & A100 80G & 8 & 5/GPU \\
    \bottomrule
  \end{tabular}
  \caption{Construction cost from the dataset preparation logs. The teacher stage dominates and runs on a single A100, whereas native asset export is lightweight and parallelized across 8 GPUs.}
  \label{tab:construction_cost}
\end{table}

\subsection{Temporal Consistency}
\label{sec:distill_temporal}

Temporal coherence is especially important for a native dynamic 3DGS dataset. Even if a sequence looks acceptable frame by frame, excessive appearance jitter can undermine the usefulness of the asset for downstream applications such as semantic association, geometry export, and compression analysis. We therefore examine temporal stability as a dataset reliability criterion.

We first report dataset-level temporal consistency over all 12 released scenes using tOF. Table~\ref{tab:dataset_temporal_tof} summarizes the result. The overall mean tOF across datasets is 0.1310. Indoor MeetRoom and several N3DV scenes remain in a relatively low tOF regime, while the harder sports sequences VRU\_dg4 and VRU\_gz show substantially larger temporal difficulty, consistent with their large-amplitude human motion, fast viewpoint changes, and wider camera coverage.

\begin{table}[t]
  \centering
  \small
  \setlength{\tabcolsep}{6pt}
  \renewcommand{\arraystretch}{1.12}
  \begin{tabular}{lcc}
    \toprule
    Dataset & Cameras & tOF$\downarrow$ \\
    \midrule
    Dance\_Dunhuang\_Pair\_1080 & 6 & 0.113313 \\
    VRU\_dg4 & 4 & 0.196019 \\
    VRU\_gz & 34 & 0.228180 \\
    coffee\_martini & 1 & 0.094800 \\
    cook\_spinach & 1 & 0.178051 \\
    cut\_roasted\_beef & 1 & 0.136177 \\
    discussion & 1 & 0.096608 \\
    flame\_salmon & 1 & 0.097311 \\
    flame\_steak & 1 & 0.146693 \\
    sear\_steak & 1 & 0.121817 \\
    trimming & 1 & 0.079694 \\
    vrheadset & 1 & 0.083080 \\
    \bottomrule
  \end{tabular}
  \caption{Dataset-level temporal consistency on DyGS-Dataset measured by tOF. Lower is better.}
  \label{tab:dataset_temporal_tof}
\end{table}
\begin{figure*}[t]
  \centering
  \includegraphics[alt={Three plots compare PSNR, SSIM, and LPIPS against compressed size for four codecs on the Dunhuang sequence.},width=0.88\linewidth]{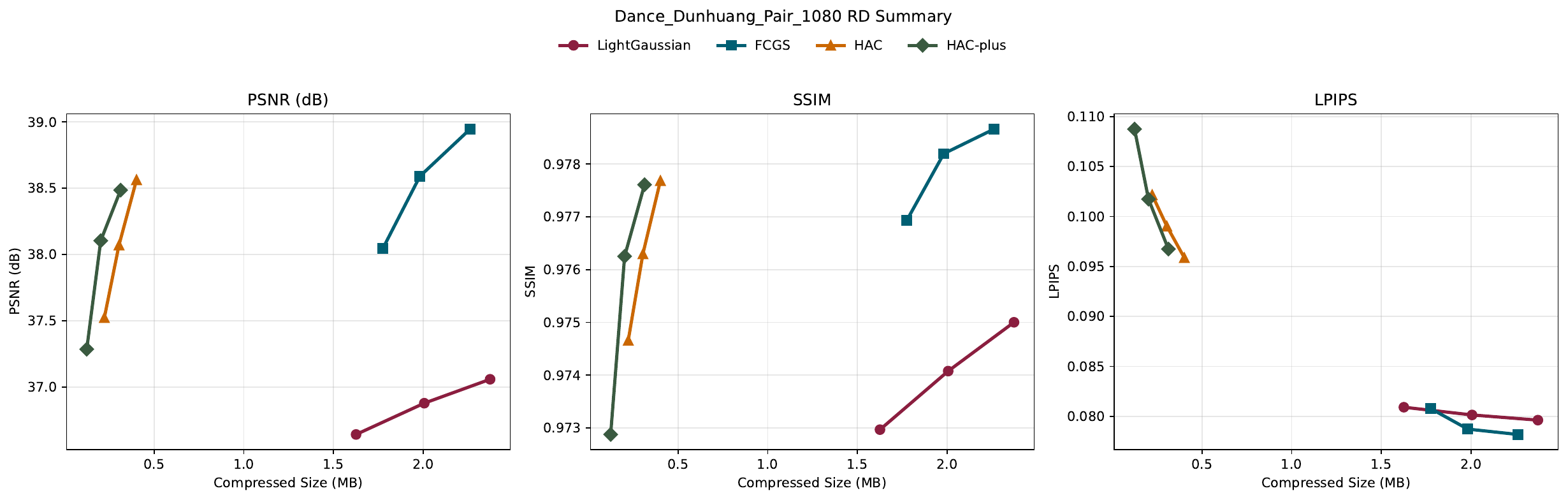}
  \caption{Representative rate--distortion comparison on Dance\_Dunhuang\_Pair\_1080 with four native Gaussian compression methods. The quality--size trade-offs indicate that DyGS-Dataset is suitable for compression evaluation.}
  \label{fig:compression_rd_summary}
\end{figure*}

To verify that freezing the inherited decoder MLPs is necessary for temporal stability, we additionally compare the current frozen-MLP teacher with a variant that updates these decoder MLPs during reconstruction. Table~\ref{tab:freeze_mlp_temporal_group} reports the tOF averages grouped by source collection. The unfrozen variant is consistently worse in every group, and its overall mean rises from 0.1310 to 0.1575. The gap is especially large on VRU and Dunhuang, indicating that MLP freezing is particularly important under fast sports motion and large-amplitude non-rigid motion.

\begin{table}[t]
  \centering
  \footnotesize
  \setlength{\tabcolsep}{10pt}
  \renewcommand{\arraystretch}{1.12}
  \begin{tabular}{lccc}
    \toprule
    Group & \makecell[c]{Frozen\\MLP} & \makecell[c]{Unfrozen\\MLP} & \makecell[c]{$\Delta$\\(U - F)} \\
    \midrule
    Dunhuang & 0.1133 & 0.1621 & +0.0488 \\
    N3DV & 0.1291 & 0.1476 & +0.0184 \\
    MeetRoom & 0.0865 & 0.1019 & +0.0154 \\
    VRU & 0.2121 & 0.2682 & +0.0561 \\
    \bottomrule
  \end{tabular}
  \caption{Effect of freezing inherited decoder MLPs on tOF. Values are source-collection means; lower is better.}
  \label{tab:freeze_mlp_temporal_group}
\end{table}

For the representative sequence Dance\_Dunhuang\_Pair\_1080, the released native assets achieve an overall mean of 0.1133 in tOF and 0.1275 in tLP100 under the evaluation protocol described above. These values indicate that the frame-to-frame change pattern of the rendered sequence is well aligned with that of the reference video.

Figure~\ref{fig:distill_temporal_visualization} further illustrates this behavior: the window for cam10 (frames $95 \rightarrow 100$) shows well aligned temporal change maps and optical-flow patterns, with the rendered sequence closely matching the aligned ground truth. These observations confirm strong temporal consistency on this representative sequence.

\subsection{Compression Baseline}
\label{sec:compression_baseline}

We further test whether DyGS-Dataset supports native Gaussian compression analysis using four representative methods---LightGaussian \cite{lightgaussian}, FCGS \cite{fcgs}, HAC \cite{hac}, and HAC-plus \cite{hacplus}---on representative sequences from Dunhuang, VRU, N3DV, and MeetRoom under several compression settings.

As shown in Figure~\ref{fig:compression_rd_summary}, the released assets can be compressed by multiple methods while maintaining consistent quality--size trade-offs, confirming that DyGS-Dataset is suitable for compression evaluation.

\section{Conclusion and Future Work}
\label{sec:conclusion}

We presented DyGS-Dataset, a native dynamic 3DGS dataset released as temporally organized explicit Gaussian assets and built through a two-stage teacher-to-native pipeline. Our experiments show that the released assets preserve rendering fidelity after export, remain temporally stable, and support asset-level studies such as compression, rendering, editing, and interaction. Future work will expand scene coverage and metadata for a broader range of downstream tasks.

\section*{Acknowledgments}
This work was financially supported by the PCL-CMCC Foundation for Science and Innovation (Grant No. SQ2510230001), the Fundamental and Interdisciplinary Disciplines Breakthrough Plan of the Ministry of Education of China (Grant No. JYB2025XDXM413), the Guangdong Provincial Key Laboratory of Ultra High Definition Immersive Media Technology (Grant No. 2024B1212010006), the Outstanding Talents Training Fund in Shenzhen, and the Shenzhen Science and Technology Program (Grant No. SYSPG20241211173440004).

\AddToHookNext{shipout/after}{\balance}
\bibliographystyle{abbrvnat}
\bibliography{references}
\end{document}